\documentclass[letterpaper]{article} 
\usepackage[preprint]{aaai2027}  
\usepackage[hyphens]{url}  
\usepackage{graphicx} 
\usepackage{natbib}  
\usepackage{caption} 
\usepackage{algorithm}
\usepackage{algorithmic}

\usepackage{newfloat}
\usepackage{listings}
\DeclareCaptionStyle{ruled}{labelfont=normalfont,labelsep=colon,strut=off} 
\floatstyle{ruled}
\newfloat{listing}{tb}{lst}{}
\floatname{listing}{Listing}

\usepackage{booktabs}
\usepackage{array}

\usepackage{amsmath}
\usepackage{amssymb}

\title{TAILOR: Tailoring Tree Ensembles with LLM-Elicited Tail Priors}
\author{
    Yi Zhou\textsuperscript{\rm 1},
    Xuan Yao\textsuperscript{\rm 1}\corresponding,
    Shuping Li\textsuperscript{\rm 1},
    Basil Kuok\textsuperscript{\rm 1,\rm 2},
    Kelvin J.L. Koa\textsuperscript{\rm 1},
    Ke-Wei Huang\textsuperscript{\rm 1}
}
\affiliations{
    \textsuperscript{\rm 1}Asian Institute of Digital Finance, National University of Singapore, Singapore\\
    \textsuperscript{\rm 2}Massachusetts Institute of Technology, Cambridge, MA, USA\\
    zhouyi02@nus.edu.sg, yaoxuan@nus.edu.sg, aidf.li@nus.edu.sg,\\
    basil\_k@mit.edu, dcskkjl@nus.edu.sg, dishkw@nus.edu.sg
}

\begin{document}

\maketitle
\begin{abstract}
Tree ensembles, such as LightGBM, are highly effective for tabular prediction but fundamentally fail at extrapolation: once an input moves beyond the observed feature range, finite trees route it to a boundary leaf and return a constant prediction. Improving this behavior is intrinsically difficult because training data provide no evidence regarding how the response should evolve outside its support. We introduce TAILOR, a framework that translates qualitative tail knowledge elicited from large language models (LLMs) into conservative extrapolation modeling for tree ensembles. For each influential feature, an LLM specifies the admissible target support and a qualitative tail prior describing the direction and regime of the response, such as steady, decelerating, accelerating, or turning. TAILOR compiles this prior into a support-preserving smooth continuation, estimating its magnitude exclusively from observed data. To preserve multivariate structure, a conditional transport mechanism models how remaining covariates shift along their estimated conditional path as the selected feature extends beyond its training range. This structured continuation is then integrated into the ensemble to govern out-of-range predictions, leaving all in-range predictions strictly unchanged. Experiments across diverse real-world regression datasets demonstrate that TAILOR improves out-of-range predictive accuracy over standard tree ensembles and competing extrapolation baselines, while effectively limiting degradation when an elicited prior is uninformative. These findings establish a practical and robust approach for combining semantic knowledge with data-driven models when predictions must extend beyond observed support.
\end{abstract}

\begin{links}
    \link{Code}{https://github.com/tj-zyyyyyyy/TAILOR}
\end{links}

\section{Introduction}

Gradient-boosted decision trees are among the most widely used models for tabular regression. Implementations such as LightGBM and XGBoost are fast and accurate, and they remain difficult to outperform when test points resemble the training data \cite{ke2017lightgbm,chen2016xgboost,grinsztajn2022tree}. These models fit a step function on each subspace of features. When a feature moves beyond its training range, no further partitioning exists, so the out-of-range (OOR) prediction is a constant learned from the border leaf. Any trend continuing past the training range is not captured \cite{malistov2019extrapolation}.

This limitation matters in applications where the feature can extend beyond the observed range and the tail continues to trend. During an unprecedented heat wave, for example, temperature may exceed every value in the training data while electricity demand or equipment-failure risk continues to rise. Similarly, a regime shift in financial markets may drive volatility, credit spreads, or funding costs beyond their historical ranges while default or liquidity risk continues to worsen. In both cases, a tree returns the same boundary-leaf prediction regardless of how extreme the input becomes. More flexible models (such as deep learning models) are not guaranteed to resolve the problem \cite{xu2021neuralextrapolation}, as the difficulty is more fundamental. Beyond the observed range there are no data to indicate how the target should continue, so a flat prediction is a reasonable default rather than a modeling error. A nonlinear model may perform well only when its default tail behavior matches the true pattern, but performs poorly when it is far from the true pattern. Thus, one way to improve the extrapolation behavior is to inject outside priors about the tail shape rather than relying on the training data.

We obtain these priors from an LLM. From a description of the dataset and the features, the model classifies only the \emph{qualitative} shape of each feature's tail, for example whether the target tends to rise, saturate, or turn as the feature moves beyond the observed range. This LLM does not predict the target variable directly. This design mimics the real-world domain expert's knowledge about the relationship between input features and the target variable. We then propose a new framework to turn each qualitative description of shape into synthetic training data for OOR prediction. The correction is applied only to OOR rows, and predictions inside the range remain unchanged and match LightGBM by construction.

Across a broad collection of real-world regression datasets, the method generally improves OOR accuracy while avoiding catastrophic loss on any dataset, which supports the effectiveness and bounded downside of our design.

Our contributions are as follows.
\begin{itemize}
\item We frame the extrapolation failure of tree ensembles as a missing-prior problem, and argue that improving on the flat default requires information from outside the training range, which we supply as synthetic tail data.
\item We develop TAILOR, which elicits qualitative tail priors from an LLM and compiles them into synthetic beyond-range data whose magnitude is estimated in-distribution by a gated local-polynomial fit. A conditional transport places these points along the in-distribution conditional path to generate realistic synthetic pairs for data augmentation in OOR LightGBM training.
\item On a broad benchmark of real-world regression datasets, TAILOR generally outperforms LightGBM and extrapolation baselines in the OOR region.
\end{itemize}

\section{Related Work and Theory}
\subsection{Out-of-Range (OOR) Extrapolation}

We study \emph{finite-sample feature-range extrapolation}. Observations arise from a single underlying population with an unchanged conditional law,
\begin{equation}
P_{\mathrm{tr}}(Y \mid X) = P_{\mathrm{te}}(Y \mid X) = P(Y \mid X),
\label{eq:fixed_joint_distribution}
\end{equation}
while test inputs may fall beyond the empirical feature range covered by the finite model-fitting sample.

Let $\mathcal{D}_{\mathrm{tr}} = \left\{ (\mathbf{x}_i,y_i) \right\}_{i=1}^{n}$ denote the model-fitting sample, and let $\mathcal{J}$ contain the continuous features used to define the extrapolation region. For each feature $j\in\mathcal{J}$, define the empirical training boundaries $\underline{x}_{j,n} = \min_{1\leq i\leq n}x_{ij}$ and $\overline{x}_{j,n} = \max_{1\leq i\leq n}x_{ij}$. The empirical feature range is
$\mathcal{R}_{n}(\mathcal{J}) = \prod_{j\in\mathcal{J}} \left[ \underline{x}_{j,n}, \overline{x}_{j,n} \right].$
We define the \emph{out-of-range} region as
$\mathcal{E}_{n}^{\mathrm{OOR}}(\mathcal{J}) = \left\{ \mathbf{x}: \mathbf{x}_{\mathcal{J}} \notin \mathcal{R}_{n}(\mathcal{J}) \right\}.$
We use \emph{OOR prediction} and \emph{feature-range extrapolation} for this finite-sample problem. This definition is consistent with regression extrapolation as prediction beyond the range covered by the training observations \cite{buritica2024progression}. This setting is different from several learning problems.

\paragraph{Out-of-distribution prediction and dataset shift.}
A broader distribution-shift formulation assumes
$P_{\mathrm{tr}}(X,Y) \neq P_{\mathrm{te}}(X,Y)$ \cite{morenotorres2012datasetshift}.
Important special cases include covariate shift, $P_{\mathrm{tr}}(X) \neq P_{\mathrm{te}}(X)$, and label shift,
$P_{\mathrm{tr}}(Y) \neq P_{\mathrm{te}}(Y)$. In our problem, the underlying population and conditional law $P(Y \mid X)$ are unchanged, and the mismatch arises from test inputs lying outside the fitted feature range. We therefore use OOR rather than OOD.

\paragraph{Concept drift.}
Concept drift concerns temporal changes in the predictive relationship \cite{gama2014conceptdrift}, commonly formalized as $P_{t_1}(Y\mid X) \neq P_{t_2}(Y\mid X)$ for some $t_1\neq t_2$.
TAILOR assumes that $P(Y \mid X)$ remains fixed. Extreme values may occur at prediction time, but their relationship with the target is the same underlying function as before.

\paragraph{Transfer learning.}
Transfer learning transfers information from a source domain or task to a distinct target domain or task \cite{pan2010transfer}. Our setting has no distinct source and target domains. Training and prediction share the same dataset, variables, task, and data-generating distribution.

\subsection{Methods for Feature-Range Extrapolation}
Existing methods impose different continuation structures. Extrapolating boosted trees and ensembles with piecewise-linear leaves extend trends estimated within the observed range \cite{malistov2019extrapolation,shi2019piecewise}. Local linear forests use forest-based neighborhoods together with local linear adjustment, reducing boundary bias under smoothness assumptions \cite{friedberg2021local}. These methods can extrapolate when the estimated local trend remains valid beyond the boundary, but the unseen responses cannot verify that assumption \cite{loh2007extrapolation}.

Other approaches introduce probabilistic or structural models \cite{andonovikj2026uncertainty}. BART-GP retains BART within a leaf's observed range and applies a leaf-local Gaussian process outside that range \cite{wang2023bartgp}. Engression models the conditional response distribution and provides extrapolation guarantees under correctly specified conditions \cite{shen2025engression}. Progression maps predictor and response margins to a common tail scale and imposes an extreme-value-motivated continuation of the response \cite{buritica2024progression}. The effectiveness of each approach depends on its selected functional or structural assumption remaining valid in the unobserved range. TAILOR addresses the same OOR problem using feature semantics as an additional source of information. Conceptually, TAILOR could complement existing methods to enhance their performance.

\subsection{Semantic Priors and Synthetic Augmentation}

Prior work has used LLMs to elicit feature-target relationships or parameter priors for tabular models \cite{zhu2023llmpriors,capstick2025autoelicit,gouk2024automated,riegler2025using}, or instantiated functional priors through synthetic training tasks \cite{lee2025scaling}. These methods (not for OOR prediction) typically rely on LLMs to generate complete statistical prior distributions. TAILOR, in contrast, uses LLMs strictly to elicit the admissible support and basic qualitative shape of $\mathbb{E}[Y \mid X]$. We empirically demonstrate that even limited qualitative information is sufficient to significantly improve OOR prediction accuracy.

\section{Methodology}
\label{sec:method}

\subsection{Overview}
\label{sec:method_overview}

\begin{figure*}[!t]
\centering
\includegraphics[width=0.7\textwidth]{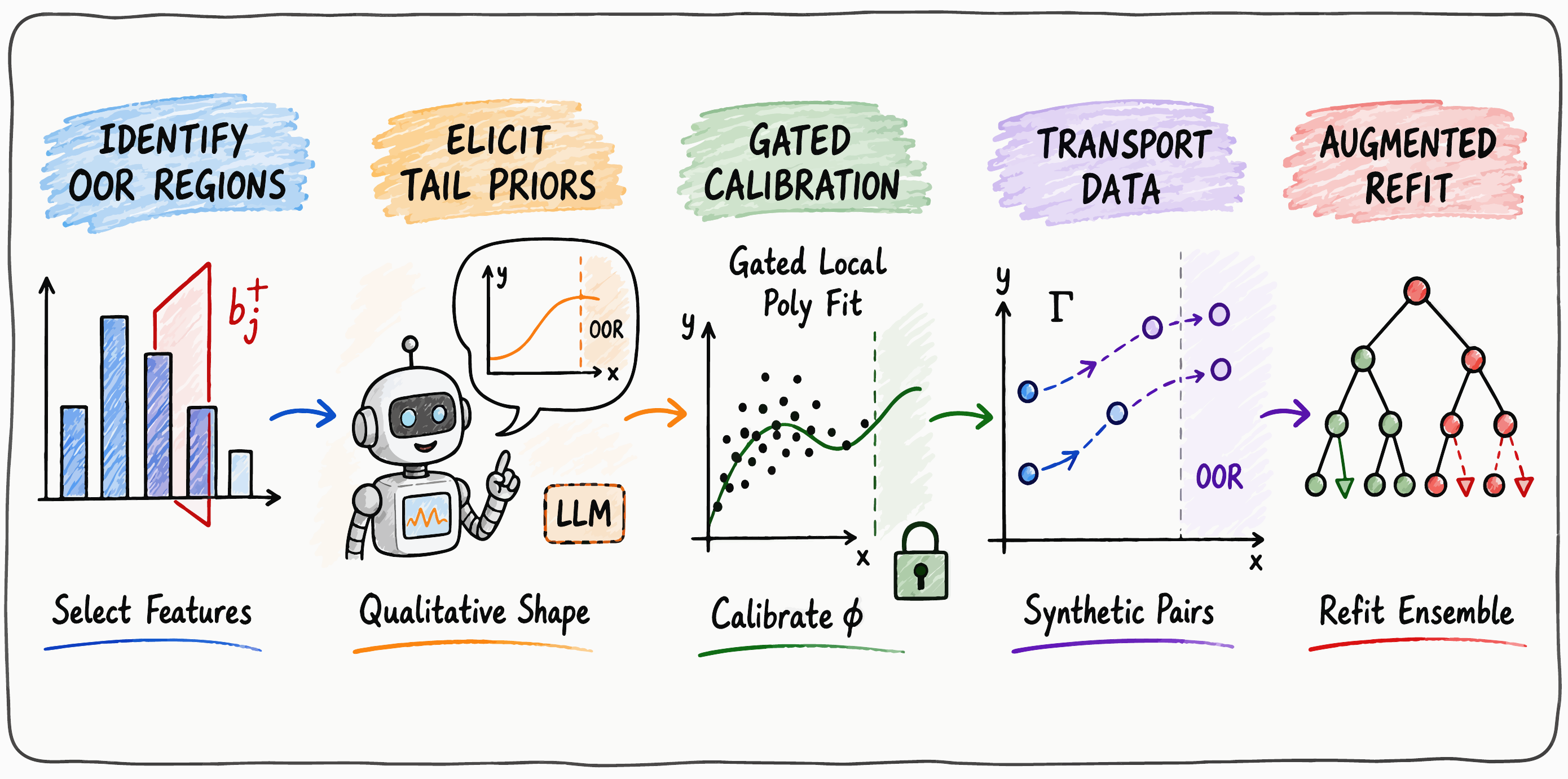}
\caption{TAILOR pipeline. Influential continuous features fix the empirical boundary $b_j^{s}$, an LLM supplies the target support and a qualitative tail prior there, and that prior compiles into a gated continuation $\phi_{j,s}$ calibrated on observed behavior. Synthetic pairs transported along $\boldsymbol{\Gamma}_{j,s}$ refit the ensemble, which serves out-of-range points only.}
\label{fig:tailor_pipeline}
\end{figure*}

TAILOR augments a tree ensemble with feature-specific synthetic observations that encode plausible continuation behavior beyond the empirical training range (Figure~\ref{fig:tailor_pipeline}).

Let $\mathcal{D} = \left\{ (\mathbf{x}_i,y_i) \right\}_{i=1}^{n}$, with $\mathbf{x}_i\in\mathbb{R}^{p}$, denote a model-fitting sample, and let
$f_{0}:\mathbb{R}^{p}\rightarrow\mathbb{R}$ be the base LightGBM predictor fitted on $\mathcal{D}$. From the continuous inputs, we select a set
$\mathcal{J} = \{j_1,\ldots,j_k\} \subseteq \{1,\ldots,p\}$ containing the $k$ features with the largest LightGBM gain importance. Feature selection uses only the training data. The selection procedure can be any method and is not part of our proposed new solution.

For each $j\in\mathcal{J}$, define the marginal lower and upper border thresholds
\begin{equation}
\tau_{j}^{-} = \widehat{Q}_{0.10}(X_j), \qquad \tau_{j}^{+} = \widehat{Q}_{0.90}(X_j),
\label{eq:border_quantiles}
\end{equation}
where $\widehat{Q}_{q}(X_j)$ is the empirical quantile of $X_j$ in the model-fitting sample. The corresponding marginal border sets are
\begin{equation}
\mathcal{B}_{j}^{-} = \left\{ i:x_{ij}\leq \tau_{j}^{-} \right\}, \qquad \mathcal{B}_{j}^{+} = \left\{ i:x_{ij}\geq \tau_{j}^{+} \right\}.
\label{eq:border_sets}
\end{equation}
The empirical feature boundaries are $b_j^{-} = \min_{1\leq i\leq n}x_{ij}$ and $b_j^{+} = \max_{1\leq i\leq n}x_{ij}$.
Border membership is defined marginally: whether observation $i$ belongs to $\mathcal{B}_{j}^{s}$ depends only on its value of feature $j$. The decile thresholds in \eqref{eq:border_quantiles} identify observations informative about local tail behavior, whereas $b_j^{-}$ and $b_j^{+}$ define the empirical range beyond which a prediction is OOR.

For notational convenience, let $s\in\{-1,+1\}$ denote the lower and upper sides, respectively, and write $b_j^{s} = b_j^{-}$ or $b_j^{+}$. TAILOR constructs a feature-side continuation for each pair $(j,s)$ for which the elicited prior is active and the observed data provide compatible directional evidence.

\subsection{LLM-Elicited Support and Tail Prior}
\label{sec:prior}

The extrapolation region contains no observed outcomes from which the response continuation can be identified nonparametrically. TAILOR therefore obtains a qualitative prior from an LLM using a dataset card containing the target definition and the names, descriptions, and units of the continuous features. The LLM does not observe target values, fitted residuals, validation outcomes, or model-comparison results. Elicitation is performed once for each dataset, and the resulting prior is frozen before evaluation.

The elicited prior contains two components. The first is the admissible support $\mathcal{Y} \in \{ \mathbb{R}, [L,\infty), (-\infty,U], [L,U] \}$ of the target conditional mean $\mathbb{E}[Y \mid \mathbf{X}]$. Bounds are declared from the definition, rather than from the empirical minimum or maximum of the measured target.

The second component is a qualitative rule for each influential feature and side. For each $(j,s)$, the LLM returns $\mathcal{P}_{j,s} = ( a_{j,s}, r_{j,s}, c_{j,s} )$, where $a_{j,s}\in\{-1,0,+1\}$ is the expected initial direction (e.g., $Y$ is increasing or decreasing in $X_j$), $r_{j,s}$ is a qualitative regime (e.g., the second-order derivative: $Y$ is increasing but converges to a constant, or increasing and accelerating), and
$c_{j,s}\in[0,1]$ is the elicited confidence. A direction of $0$ denotes explicit abstention. We use the regime vocabulary $r_{j,s} \in \{$steady, decelerating, accelerating, turning$\}$. These regimes describe qualitative restrictions on the raw target scale, not numerical effect sizes; under a nonzero initial slope and constant-sign curvature they are exhaustive, excluding multi-turn and periodic tails.

\subsection{Support-Preserving Tail Continuation}
\label{sec:continuation}

TAILOR represents the conditional mean $\mu(\mathbf{x}) = \mathbb{E}[Y\mid \mathbf{X}=\mathbf{x}]$ on a transformed scale via a bijection $g$ from the interior of $\mathcal{Y}$ to $\mathbb{R}$, so any continuation on this scale maps back to a valid label. We define $g(\mu)$ and $g^{-1}(\eta)$ as follows:
\begin{equation}
\begin{array}{l@{\quad}l@{\quad}l}
\mathcal{Y} & g(\mu) & g^{-1}(\eta) \\ \hline
\mathbb{R} & \mu & \eta \\
{[L,\infty)} & \log(\mu-L) & L+\exp(\eta) \\
(-\infty,U] & \log(U-\mu) & U-\exp(\eta) \\
{[L,U]} & \log\frac{\mu-L}{U-\mu} & L+(U-L)\sigma(\eta)
\end{array}
\label{eq:support_link}
\end{equation}
where $\sigma(\eta)=(1+\exp(-\eta))^{-1}$. Boundary values are projected into $\operatorname{int}(\mathcal{Y})$ via $\Pi_{\mathcal{Y}}$ before $g$ is applied.

For each active feature-side pair $(j,s)$, TAILOR defines a continuation
$\phi_{j,s}:\mathbb{R}_{+}\rightarrow\mathbb{R}$ with $\phi_{j,s}(0)=0$, where $d\geq0$ is the extrapolation depth beyond the empirical boundary $b_j^s$. The anchoring condition ensures that the continuation introduces no jump at depth zero on the transformed scale.

Because the upper-support transformation in \eqref{eq:support_link} is decreasing, define its orientation as $\omega_g = \operatorname{sign} ( \partial g(\mu)/\partial \mu ) \in\{-1,+1\}$. The elicited direction on the transformed scale is $\widetilde{a}_{j,s} = \omega_g a_{j,s}$. The continuation is selected from a fixed low-dimensional family satisfying the restrictions in Table~\ref{tab:shape_constraints}. The family is fixed before observing the benchmark results.

\begin{table}[!tb]
\centering
{\small
\setlength{\tabcolsep}{1mm}
\begin{tabular}{llp{0.40\columnwidth}}
\toprule
Regime & Continuation $\phi_{j,s}(d)$ & \raggedright Shape restriction on $\phi_{j,s}$ for $d\geq0$ \tabularnewline
\midrule
steady & $\overline{D}_{1,j,s}\,d$ & \raggedright $\widetilde{a}_{j,s}\phi'_{j,s}(d)\geq0$ with constant first-order continuation \tabularnewline
\addlinespace[3pt]
decelerating & $\overline{D}_{1,j,s}\log(1+d)$ & \raggedright $\widetilde{a}_{j,s}\phi'_{j,s}(d)\geq0$ and $\widetilde{a}_{j,s}\phi''_{j,s}(d)\leq0$ \tabularnewline
\addlinespace[3pt]
accelerating & $\overline{D}_{1,j,s}\,d+\tfrac{1}{2}\overline{D}_{2,j,s}\,d^{2}$ & \raggedright $\widetilde{a}_{j,s}\phi'_{j,s}(d)\geq0$ and $\widetilde{a}_{j,s}\phi''_{j,s}(d)\geq0$ \tabularnewline
\addlinespace[3pt]
turning & $\overline{D}_{1,j,s}\,d+\tfrac{1}{2}\overline{D}_{2,j,s}\,d^{2}$ & \raggedright $\widetilde{a}_{j,s}\phi'_{j,s}(0)>0$ and the first derivative is permitted to change sign once \tabularnewline
\bottomrule
\end{tabular}}
\caption{\textbf{Qualitative restrictions on the transformed continuation.} Every continuation matches $\overline{D}_{1,j,s}$ at $d=0$; accelerating and turning share the quadratic basis, additionally match $\overline{D}_{2,j,s}$, and differ only in its sign.}
\label{tab:shape_constraints}
\end{table}

\subsection{Data-Adaptive Magnitude Calibration}
\label{sec:magnitude}

The LLM determines only the qualitative shape (direction, regime, and confidence); TAILOR estimates the continuation magnitude from observed data. For a feature-side pair $(j,s)$, define the standardized boundary coordinate $u_{ij,s} = s(x_{ij}-b_j^s)/\sigma_j$, where $b_j^s$ is the empirical boundary and $\sigma_j$ is the training standard deviation of $X_j$. Observed rows then satisfy $u_{ij,s}\leq 0$, synthetic rows lie at $u=d>0$, and derivatives are evaluated at $u=0$. We estimate the raw conditional mean via a local polynomial $\widehat{\mu}_{j,s}^{A}(u) = \sum_{\ell=0}^{q} \widehat{c}_{\ell,j,s}^{A}u^{\ell}$ for order $q\in\{1,2\}$ and scope $A\in\{\mathrm{all}, \mathrm{bord}\}$ (the complete sample versus the marginal border set). The intercept $\widehat{c}_{0,j,s}^{A}$ is projected into the interior of $\mathcal{Y}$, and the transformed-scale boundary derivatives follow via the chain rule as
\begin{equation}
\begin{split}
\widehat{D}_{1,j,s}^{A} &= g'(\widehat{c}_{0,j,s}^{A})\,\widehat{c}_{1,j,s}^{A}, \\
\widehat{D}_{2,j,s}^{A} &= g''(\widehat{c}_{0,j,s}^{A})(\widehat{c}_{1,j,s}^{A})^2 + 2g'(\widehat{c}_{0,j,s}^{A})\,\widehat{c}_{2,j,s}^{A}.
\end{split}
\label{eq:chain_rule}
\end{equation}
To prevent an elicited prior from overriding contradictory observed evidence, we retain a derivative only when the global and border estimates agree with its required sign $\xi\in\{-1,+1\}$. We define the consensus operator
\begin{equation}
\begin{split}
\mathcal{G}_{\xi}(d_1,d_2) &= \xi \left[ \min \left\{ \xi d_1, \xi d_2 \right\} \right]_{+}, \\
&\quad [z]_{+}=\max\{z,0\}.
\end{split}
\label{eq:consensus_gate}
\end{equation}
This operator returns zero on disagreement and otherwise retains the smaller magnitude. Like a minmod limiter, \eqref{eq:consensus_gate} shrinks aligned slopes toward LightGBM's constant default. The accepted first-order derivative is $\overline{D}_{1,j,s} = \mathcal{G}_{\widetilde{a}_{j,s}} ( \widehat{D}_{1,j,s}^{\mathrm{all}},\allowbreak \widehat{D}_{1,j,s}^{\mathrm{bord}} )$. When a regime requires curvature, the accepted second derivative $\overline{D}_{2,j,s}$ is computed analogously using sign $\xi_{2,j,s}$ from Table~\ref{tab:shape_constraints}. The continuation $\phi_{j,s}$ is calibrated to match these accepted derivatives at $d=0$ while satisfying its regime constraints. If $\overline{D}_{1,j,s}=0$, the prior abstains. For an accelerating prior, unavailable second-order evidence yields a conservative linear continuation; a turning prior activates only when both the initial direction and reversal-inducing curvature are supported.

\subsection{Conditional Tail Augmentation}
\label{sec:augmentation}

A synthetic observation must extend the routing feature while preserving local covariate dependence. For each active pair $(j,s)$, we estimate a local conditional path $\boldsymbol{\Gamma}_{j,s} = \partial \mathbb{E} [ \mathbf{X}_{-j} \mid X_j=x_j ] / \partial x_j |_{x_j=\tau_j^s}$. Each coordinate is regressed on the routing feature over both the full sample and the border band using a first-order fit and the consensus gate \eqref{eq:consensus_gate}; a coordinate moves only when both slopes share a sign, so the border band sets the local scale.

We transport each seed $i\in\mathcal{B}_j^s$ along this path to the boundary $b_j^s$, creating the anchor $\mathbf{x}_{i}^{\mathrm{anc}} = \big(b_j^s, \, \mathbf{x}_{i,-j} + \boldsymbol{\Gamma}_{j,s} ( b_j^s-x_{ij} )\big)$. Because the anchor's routing coordinate is $b_j^s$, the base LightGBM supplies a boundary prediction $\mu_i^{\mathrm{anc}} = f_0 ( \mathbf{x}_i^{\mathrm{anc}} )$.

For standardized extrapolation depth $d = \lambda h_{ij,s} > 0$, where $h_{ij,s} = |b_j^s - x_{ij}|/\sigma_j$ is the seed's standardized distance to the boundary and $\lambda \in \Lambda = \{0.5,1,2,3\}$, the synthetic routing coordinate is $x_{ij}^{\mathrm{syn}}(d) = b_j^s + s\sigma_j d$ and the accompanying covariates are $\mathbf{x}_{i,-j}^{\mathrm{syn}}(d) = \mathbf{x}_{i,-j}^{\mathrm{anc}} + s\boldsymbol{\Gamma}_{j,s}\sigma_j d$. The synthetic label adds the calibrated continuation to the transformed boundary prediction:
\begin{equation}
y_{i,j,s}^{\mathrm{syn}}(d) = g^{-1} \left[ g\left( \Pi_{\mathcal{Y}} \left( \mu_i^{\mathrm{anc}} \right) \right) + \phi_{j,s}(d) \right].
\label{eq:synthetic_label}
\end{equation}
By construction, $y_{i,j,s}^{\mathrm{syn}}(0) = \Pi_{\mathcal{Y}} ( \mu_i^{\mathrm{anc}} )$ anchors to the projected base model, and $y_{i,j,s}^{\mathrm{syn}}(d) \in \operatorname{int}(\mathcal{Y})$ guarantees generated labels respect the elicited support.

Each feature-side prior is instantiated independently, and the resulting samples are pooled as $\widetilde{\mathcal{D}} = \bigcup_{j\in\mathcal{J}} \bigcup_{s\in\{-1,+1\}} \widetilde{\mathcal{D}}_{j,s}$.

\subsection{Augmented Training and OOR-Only Deployment}
\label{sec:deployment}

Let $\mathcal{F}_{\mathrm{LGB}}$ denote the LightGBM hypothesis class and let $\ell$ be the squared-error loss. TAILOR fits the augmented predictor
\begin{equation}
\begin{split}
\widehat{f}_{\mathrm{aug}} = \arg\min_{f\in\mathcal{F}_{\mathrm{LGB}}} \Big\{ &\sum_{i=1}^{n} \ell\left( y_i,f(\mathbf{x}_i) \right) \\
&+ \gamma \sum_{q=1}^{|\widetilde{\mathcal{D}}|} w_q \ell\left( \widetilde{y}_q, f(\widetilde{\mathbf{x}}_q) \right) \Big\},
\end{split}
\label{eq:augmented_objective}
\end{equation}
where $\gamma>0$ is a fixed global augmentation strength and $w_q$ incorporates the confidence associated with the corresponding elicited rule. Under squared loss, \eqref{eq:augmented_objective} corresponds to a MAP objective in which real rows form a Gaussian likelihood and each synthetic row imposes a Gaussian prior $f(\widetilde{\mathbf{x}}_q) \sim \mathcal{N}(\widetilde{y}_q, \sigma^2/(\gamma w_q))$, with LLM confidence setting its precision. Only the refitted trees $\widehat{f}_{\mathrm{aug}}$ are deployed on OOR inputs, while TAILOR reduces to $f_0$ in the non-OOR region. TAILOR performs finite extrapolation over the reach set by $\Lambda$, where continuity, target support, and bounded deviation hold for the synthetic labels; beyond the deepest synthetic points, $\widehat{f}_{\mathrm{aug}}$ returns to constant predictions. Appendix~\ref{app:algorithm} states the full procedure in pseudocode.

\section{Experiments}

We design experiments to answer the following questions.
\begin{itemize}
\item \textbf{RQ1, problem.} How much accuracy does LightGBM lose beyond the training range, and do existing extrapolation models repair the loss?
\item \textbf{RQ2, effect.} Does TAILOR improve OOR prediction accuracy, and is its downside bounded?
\item \textbf{RQ3, mechanism.} How does each component of TAILOR, the prior, the support transformation, the gate, and the generator, contribute to better performance?
\end{itemize}
Table~\ref{tab:main} and Figure~\ref{fig:benchmark} address RQ1 and RQ2. Table~\ref{tab:ablation} and Figure~\ref{fig:case} address RQ3.

\subsection{Experimental Setup}

\subsubsection{Datasets.}
We evaluate on 50 public regression datasets from diverse domains, comprising 18 from the UCI repository \cite{kelly2023uci} and 32 from Kaggle. The main inclusion criterion is a continuous target. Additionally, the input features must have explicit meta-information or sufficiently informative variable names, enabling the LLM to assess the qualitative relationship between $X$ and $Y$. The suites span 201 to 41{,}544 rows, 1 to 115 continuous features, and 0 to 59 auxiliary columns, with the full catalog and per-dataset statistics in the appendix.

\subsubsection{Evaluation protocol.}
\label{sec:experimental_protocol}

We use five-fold cross-validation. In each fold, the training split alone sets the LightGBM gain importance, top-$k$ continuous routing features (default $k=1$; Table~\ref{tab:ablation} varies $k$), and 10th/90th-percentile OOR cutoffs. Training rows beyond these cutoffs on any routing feature are dropped, and all models and preprocessing statistics are fitted on the remaining rows. The validation split is used solely for scoring and partitioned by the fitted boundaries $b_j^{s}$ and border deciles \eqref{eq:border_quantiles} into \emph{OOR} (outside the fitted range on any routing feature), \emph{Border} (in-range but inside an outer decile), and \emph{Core} (the remainder). All methods share this split; for $k=1$, OOR covers a median $20\%$ of each dataset.

\subsubsection{Compared methods.}
The comparison covers four groups. Group~A contains general machine learning models without special extrapolation features. Group~B keeps LightGBM on core and border points and uses a simple extrapolation method to predict OOR points. Group~C collects three state-of-the-art methods designed for OOR prediction. Engression fits a pre-additive-noise distributional regression that carries extrapolation guarantees under monotonicity and noise-support conditions \cite{shen2025engression}, RERF fits a random forest on the residual of a penalized linear model so that the linear term keeps a trend past the training range \cite{zhang2019rerf}, and Xtrapolation estimates the extreme directional derivatives of a fitted function inside the observed support and propagates them through a Taylor expansion to bound predictions outside it \cite{pfister2024extrapolation}. Engression and RERF are trained on all rows as in Group~A, whereas Xtrapolation wraps the fold's own LightGBM and serves the midpoint of its order-one bounds on OOR points only. Finally, TAILOR injects the elicited prior as synthetic tail data and retrains LightGBM. Hyperparameters for all groups are in the appendix.

\subsubsection{Evaluation metrics.}
To account for varying dataset scales, we report performance as a ratio to the LightGBM baseline. For each dataset, we compute the RMSE pooled across all held-out OOR observations. Aggregate metrics across the 50 datasets include the mean ratio (with a $95\%$ bootstrap confidence interval), median ratio, and win/tie/loss counts (using a $10^{-4}$ log-ratio tolerance). We assess statistical significance via a two-sided Wilcoxon signed-rank test \cite{wilcoxon1945individual} on log ratios with a Holm correction \cite{holm1979simple}.

\subsubsection{Implementation.}
All methods share one preprocessing pipeline in which features enter through two lanes. Continuous features form the extrapolation lane that supplies the routing axes and the elicited tail priors, while all remaining columns form an auxiliary lane that enters the models as frozen features. For UCI datasets, column types come from the provider metadata. For Kaggle datasets without such metadata, one offline LLM call per dataset elicits the column types from the column names and statistics. Priors are elicited offline with one LLM call per dataset (Claude Sonnet 4.6, temperature $0$) using provider descriptions and units for UCI, and titles, targets, and column names for Kaggle; each call returns the target support and one rule per feature side in a single JSON response (prompt and worked example in the appendix). The elicited JSON files are frozen, so all results are reproducible without re-elicitation. The full benchmark runs on one CPU workstation; wall-clock times and call counts are in the appendix.

\subsection{Main Comparison}

\begin{table*}[!t]
\centering
{\small
\begin{tabular}{lccccccc}
\toprule
Method & Core & Border & OOR & $95\%$ CI & $q_{50}$ & W/T/L & $p_{\mathrm{Holm}}$ \\
\midrule
\multicolumn{8}{l}{\emph{Group A. Standalone models, serving all strata}}\\
LightGBM (reference) & 1.000 & 1.000 & 1.000 & -- & 1.000 & -- & -- \\
Ridge & 1.660 & 1.631 & 1.277 & [1.02, 1.63] & 1.051 & 21/0/29 & 1.000 \\
Polynomial ridge & 1.628 & 1.818 & 22.0 & [2.91, 46.3] & 1.271 & 14/0/36 & 0.008 \\
Linear-leaf ensemble & 0.980 & 0.963 & 1.196 & [0.98, 1.48] & 0.999 & 25/0/25 & 1.000 \\
XGBoost & 0.996 & 1.013 & 1.013 & [0.99, 1.04] & 1.007 & 15/0/35 & 0.222 \\
CatBoost \cite{prokhorenkova2018catboost} & 1.007 & 1.001 & 1.041 & [1.00, 1.10] & 1.013 & 22/0/28 & 0.849 \\
Gaussian process (RBF) & 1.247 & 1.280 & 1.224 & [1.03, 1.51] & 1.118 & 15/0/35 & 0.394 \\
MLP & 1.199 & 1.205 & 1.166 & [0.95, 1.49] & 0.992 & 27/0/23 & 1.000 \\
\midrule
\multicolumn{8}{l}{\emph{Group B. Routed replacement on OOR points}}\\
\multicolumn{8}{l}{\emph{\quad border-only fit}}\\
Ridge & $\equiv 1$ & $\equiv 1$ & 1.410 & [1.01, 1.94] & 1.040 & 19/0/31 & 1.000 \\
Linear leaf & $\equiv 1$ & $\equiv 1$ & 1.532 & [1.16, 2.02] & 1.108 & 12/0/38 & 0.015 \\
Polynomial & $\equiv 1$ & $\equiv 1$ & 26.2 & [3.06, 57.2] & 1.413 & 7/0/43 & $<$0.001 \\
MLP & $\equiv 1$ & $\equiv 1$ & 1.321 & [1.07, 1.63] & 1.100 & 18/0/32 & 1.000 \\
\multicolumn{8}{l}{\emph{\quad residual, global fit}}\\
Ridge & $\equiv 1$ & $\equiv 1$ & 0.991 & [0.98, 1.00] & 0.996 & 33/3/14 & 0.158 \\
Linear leaf & $\equiv 1$ & $\equiv 1$ & 1.157 & [1.06, 1.27] & 1.033 & 18/0/32 & 0.220 \\
Polynomial & $\equiv 1$ & $\equiv 1$ & 3.563 & [1.44, 6.44] & 1.019 & 16/0/34 & 0.012 \\
MLP & $\equiv 1$ & $\equiv 1$ & 1.005 & [0.99, 1.03] & 0.996 & 26/1/23 & 1.000 \\
\multicolumn{8}{l}{\emph{\quad residual, border-only fit}}\\
Ridge & $\equiv 1$ & $\equiv 1$ & 1.007 & [0.99, 1.03] & 1.000 & 25/0/25 & 1.000 \\
Linear leaf & $\equiv 1$ & $\equiv 1$ & 1.247 & [1.11, 1.43] & 1.050 & 14/0/36 & 0.001 \\
Polynomial & $\equiv 1$ & $\equiv 1$ & 8.650 & [1.58, 18.6] & 1.100 & 9/0/41 & $<$0.001 \\
MLP & $\equiv 1$ & $\equiv 1$ & 1.021 & [1.00, 1.05] & 1.001 & 25/0/25 & 1.000 \\
\midrule
\multicolumn{8}{l}{\emph{Group C. Models designed for extrapolation}}\\
Engression & 1.442 & 1.355 & 1.079 & [0.93, 1.25] & 1.001 & 25/0/25 & 1.000 \\
RERF & 1.090 & 1.126 & 1.089 & [0.91, 1.35] & 0.990 & 29/0/21 & 1.000 \\
Xtrapolation & $\equiv 1$ & $\equiv 1$ & 3.172 & [1.46, 6.32] & 1.411 & 9/0/41 & $<$0.001 \\
\midrule
TAILOR (ours) & $\equiv 1$ & $\equiv 1$ & \textbf{0.936} & \textbf{[0.90, 0.97]} & \textbf{0.988} & \textbf{33/9/8} & \textbf{0.001} \\
\bottomrule
\end{tabular}}
\caption{\textbf{Main benchmark (50 datasets).} Core, Border, and OOR are mean RMSE ratios to LightGBM. The other columns give the $95\%$ bootstrap CI of the OOR mean, the median OOR ratio ($q_{50}$), OOR win/tie/loss counts, and Holm-corrected Wilcoxon $p$-values on OOR log ratios. $\equiv 1$ holds by construction. Group B evaluates OOR-only replacement models across fit targets (direct $y$ vs. residuals) and scopes (all rows vs. border-only); direct $y$ on all rows coincides with a Group~A row and is omitted.}
\label{tab:main}
\end{table*}

\begin{figure}[!tb]
\centering
\includegraphics[width=\columnwidth]{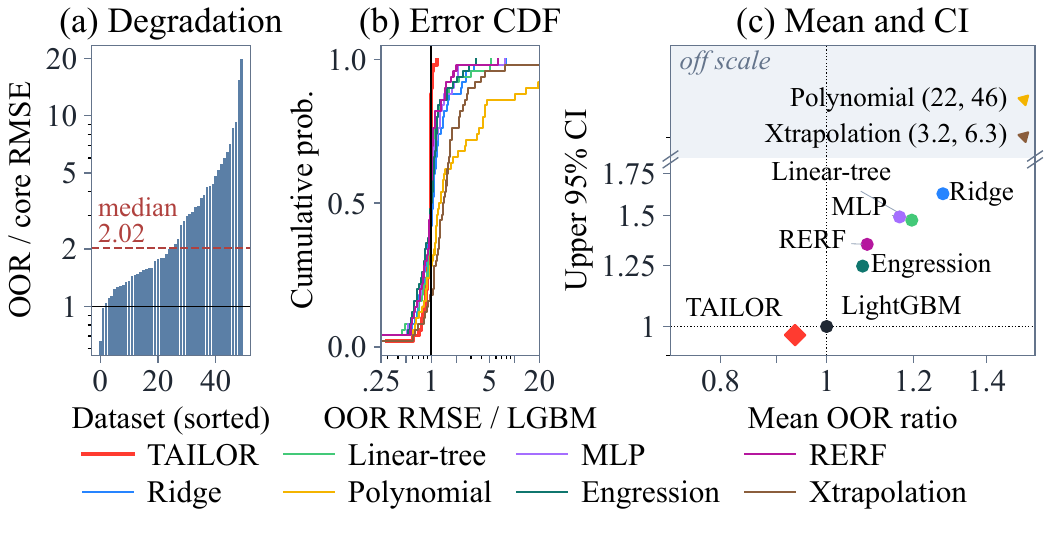}
\caption{\textbf{Beyond-range behavior over 50 datasets.} \textbf{(a)} LightGBM's OOR error is a median $2.02\times$ its core error. \textbf{(b)} Empirical CDF of per-dataset OOR ratios. Baselines show a long right tail of losses, while TAILOR concentrates at or below $1.0$ with a step of exact ties. \textbf{(c)} Mean ratio versus upper $95\%$ CI. Only TAILOR has both below $1.0$.}
\label{fig:benchmark}
\end{figure}

First, performance degrades significantly outside the training domain on most datasets. LightGBM's out-of-range (OOR) error is a median $2.02$ times its core error, exceeding the core error on 48 of the 50 datasets (Figure~\ref{fig:benchmark}a).

Second, simple model replacement fails to mitigate this degradation. The best method is a globally fitted Ridge regression on residuals, nearly identical to LightGBM. Conversely, polynomial Ridge regression performs the worst. Overall, every method in Groups~A and B is either significantly worse than or indistinguishable from LightGBM.

Third, purpose-built extrapolation models also fail to provide a uniform solution. Engression and RERF land close to LightGBM in mean OOR ratio ($1.079$ and $1.089$) with roughly even win/loss splits. Xtrapolation is the weakest of the three because its bounds diverge widely when estimated derivative ranges are broad. These methods carry theoretical guarantees under specific structural assumptions, but their mixed results indicate that fixed continuation rules succeed only when a dataset's tail shape happens to match the rule.

Finally, TAILOR is the only method that significantly outperforms LightGBM. It attains a mean OOR ratio of $0.936$ ($95\%$ CI: $[0.90, 0.97]$), a median of $0.988$, and $33$ wins, $9$ ties, and $8$ losses (Holm-corrected $p = 0.001$). Its gating mechanism safely abstains (yielding the 9 exact ties) when evidence is insufficient, and conservatively shrinks the magnitude even when priors align with the data. As shown in Figures~\ref{fig:benchmark}b and \ref{fig:benchmark}c, this conservatism limits downside risk: while TAILOR rarely achieves dramatic wins (ratio $< 0.6$), it never suffers a large loss (ratio $> 1.2$), occupying the quadrant where both mean and upper $95\%$ CI fall below $1.0$.

\subsection{Ablation Studies}

The default configuration uses $k=1$, the LLM-elicited priors, the two-scope gate with veto, and depth multipliers $\Lambda = \{0.5, 1, 2, 3\}$. In the routing-dimension sweep, each $k$ defines its own OOR set (median $20\%$, $44\%$, and $56\%$ of rows); all other rows modify only the augmentation side and share the exact $k=1$ strata and baselines of Table~\ref{tab:main}.

\begin{table}[!tb]
\centering
\setlength{\tabcolsep}{1.2pt}
{\small
\begin{tabular}{lcccc}
\toprule
Variant & OOR [$95\%$ CI] & $q_{50}$ & W/T/L & $p$ \\
\midrule
\multicolumn{5}{l}{\emph{Routing dimension}}\\
$k{=}1$ (default, 20\%) & 0.936 [.90,.97] & 0.988 & 33/9/8 & $<$0.001 \\
$k{=}3$ (44\%) & 0.946 [.91,.98] & 0.985 & 37/6/7 & $<$0.001 \\
$k{=}5$ (56\%) & 0.961 [.93,.99] & 0.990 & 32/7/11 & 0.001 \\
\midrule
\multicolumn{5}{l}{\emph{Prior source}}\\
Flat continuation & 1.016 [1.01,1.03] & 1.000 & 16/9/25 & 0.024 \\
Random prior & 1.004 [.96,1.07] & 1.000 & 22/17/11 & 0.057 \\
Identity transform & 0.939 [.90,.97] & 0.989 & 33/9/8 & $<$0.001 \\
\midrule
\multicolumn{5}{l}{\emph{Gate}}\\
No directional veto & 1.001 [.91,1.13] & 0.987 & 30/3/17 & 0.053 \\
Global scope only & 0.941 [.89,.98] & 0.990 & 29/6/15 & 0.017 \\
Border scope only & 1.044 [.94,1.18] & 0.988 & 30/7/13 & 0.036 \\
\midrule
\multicolumn{5}{l}{\emph{Generator}}\\
$\Lambda = \{0.5,1\}$ & 0.965 [.93,.99] & 0.992 & 30/10/10 & 0.001 \\
$\Lambda = \{0.5,1,2,3,5\}$ & 0.935 [.89,.97] & 0.988 & 33/9/8 & $<$0.001 \\
\midrule
\multicolumn{5}{l}{\emph{Elicitation robustness}}\\
No dataset title/abstract & 0.944 [.91,.98] & 0.987 & 32/10/8 & $<$0.001 \\
Reworded prompt & 0.938 [.89,.98] & 0.987 & 33/8/9 & $<$0.001 \\
\bottomrule
\end{tabular}}
\caption{\textbf{Ablation studies.} Each row alters one factor of the default (OOR metrics as in Table~\ref{tab:main}). ``Flat continuation'' zeros the tail increment, ``Random prior'' randomizes direction and regime, and ``Identity transform'' bypasses the support transformation. Uncorrected two-sided Wilcoxon $p$-values.}
\label{tab:ablation}
\end{table}

\textbf{Routing Dimension.} Sweeping $k$ expands the OOR region. As $k$ grows, ties drop because TAILOR injects data if \emph{any} routing feature is active. Losses rise slightly, but the gate controls their magnitude, keeping the mean ratio near $0.95$ with a $95\%$ CI upper bound below $1.0$ at every $k$. TAILOR remains the best method (full tables in the appendix).

\textbf{Prior Source.} A flat prior (zero increment) harms performance (mean $1.016$; 25 losses vs.\ 16 wins), while a random prior yields neutral results ($1.004$) because random directions either are vetoed or cancel out. The identity transform performs similarly ($0.939$) to the default, but lacks the guarantee of keeping synthetic labels within the declared support. Against a matched data-derived prior, the LLM and data directions veto each other; where they conflict, the LLM prior is usually more accurate out of range (data-derived/TAILOR ratio $1.090$ $[1.000, 1.200]$), as on \texttt{seoul\_bike\_sharing} where demand reverses at extreme temperatures ($1.21$ vs.\ TAILOR's $0.98$).

\textbf{Gate.} The gating mechanism provides crucial downside protection. Removing the directional veto doubles losses and raises the upper $95\%$ CI bound from $0.97$ to $1.13$. Furthermore, relying on a single scope (global alone at $0.941$; border alone at $1.044$) is insufficient. The two-scope minimum effectively couples prior shape with strict magnitude control.

\textbf{Generator.} Performance is robust to the depth grid. The default grid achieves $0.936$, halving it yields $0.965$, and extending to $\lambda = 5$ achieves $0.935$. The optimal depth depends on the extrapolation range the application requires.

\textbf{Elicitation Robustness.} Removing dataset titles and abstracts or rewording the elicitation prompt leaves performance essentially unchanged (paired $p = 0.63$ and $p = 0.56$ against default TAILOR), with $78\%$ and $81\%$ agreement on routing rules, respectively. This indicates that the elicited priors reflect feature semantics rather than public-benchmark memorization or brittle prompt sensitivity.

\subsection{Diagnostics}

\begin{figure}[!tb]
\centering
\includegraphics[width=\columnwidth]{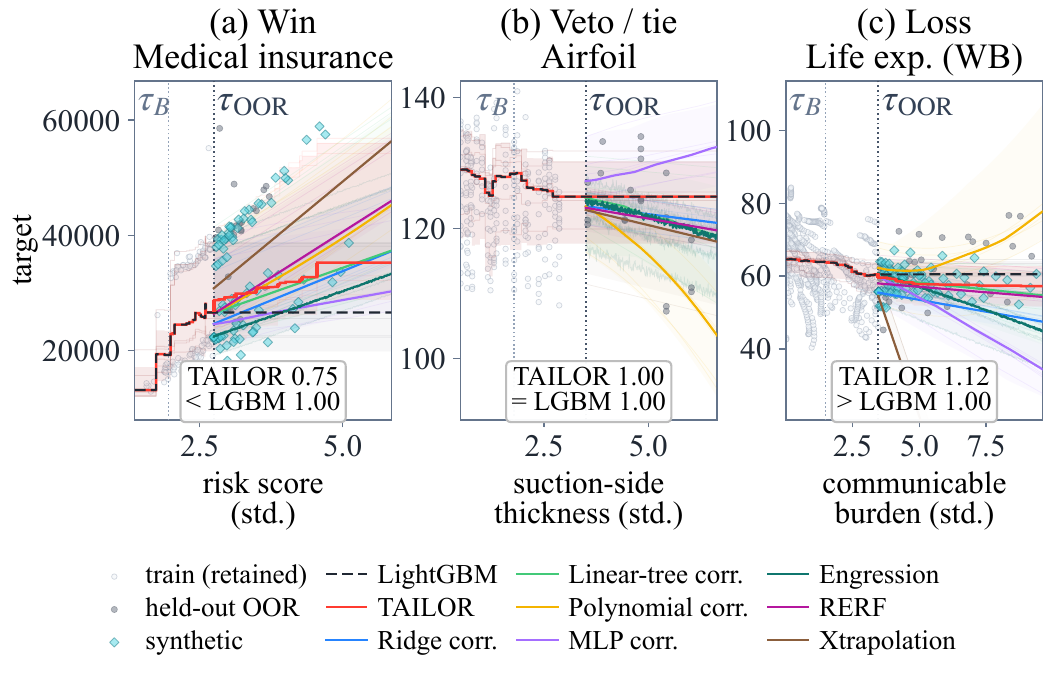}
\caption{\textbf{Mechanism case studies on the right side.} \textbf{(a)} An aligned prior passes the gate. \textbf{(b)} A contradicted prior is vetoed; TAILOR matches LightGBM. \textbf{(c)} The accepted continuation misses the realized tail; gating limits damage.}
\label{fig:case}
\end{figure}

Figure~\ref{fig:case} illustrates three behavioral modes.
\textbf{(i)~\mbox{Intended} \mbox{Gain}:} A positive prior passes the gate, providing a restrained upward continuation. While LightGBM remains flat and some correctors extrapolate too aggressively, TAILOR achieves a local error ratio of $0.75$.
\textbf{(ii)~\mbox{Safety} via \mbox{Abstention}:} The data contradict the prior direction. The gate vetoes the injection, so TAILOR matches LightGBM. This mechanism explains the exact ties in Table~\ref{tab:main}.
\textbf{(iii)~\mbox{Bounded} \mbox{Failure}:} When the realized OOR tail deviates from the model, LightGBM's flat boundary is hard to beat ($1.00$). With the gate, TAILOR incurs a minor loss ($1.12$) compared to other correctors.
These cases confirm TAILOR's design logic: it commits when prior and data align, abstains upon conflict, and bounds errors when it misses the realized tail.

\section{Conclusion}

Tree ensembles return constant predictions beyond the training range because finite samples provide no evidence for OOR continuation. Framing this failure as a missing-prior problem, we introduced TAILOR. It elicits qualitative tail priors from an LLM, compiles them into support-preserving continuations with data-calibrated magnitudes, and augments LightGBM using synthetic OOR pairs. By design, in-range predictions remain identical to the base model. 

Across 50 regression datasets, TAILOR achieves a median OOR error ratio of $0.988$ against LightGBM ($33$ wins, $9$ designed ties, $8$ losses). Among the evaluated methods---including three dedicated extrapolation baselines---TAILOR is the only one with statistically significant improvement after multiplicity correction. Ablation studies show that elicited semantic priors contribute to these gains, while the two-scope gate limits observed downside risk (maximum ratio $1.17$). Because we evaluate on public benchmarks, the accuracy of the elicited priors may partially reflect the language model's pre-existing dataset familiarity; validating this approach on proprietary data remains an important open question. In our current formulation, tail directions are determined by the routing feature while other covariates shift the response level; extending TAILOR to covariate-dependent directions, more complex tail patterns, and architectures beyond tree ensembles remains future work.

\bibliography{aaai2027}

\appendix
\renewcommand{\topfraction}{0.9}
\renewcommand{\bottomfraction}{0.8}
\renewcommand{\textfraction}{0.07}
\renewcommand{\floatpagefraction}{0.8}
\renewcommand{\dbltopfraction}{0.9}
\renewcommand{\dblfloatpagefraction}{0.8}
\setcounter{topnumber}{3}
\setcounter{dbltopnumber}{3}
\setcounter{totalnumber}{5}
\renewcommand{\thetable}{A\arabic{table}}
\renewcommand{\thefigure}{A\arabic{figure}}
\renewcommand{\thealgorithm}{A\arabic{algorithm}}
\renewcommand{\thelisting}{A\arabic{listing}}
\renewcommand{\thelstlisting}{A\arabic{lstlisting}}

\section{Algorithm}
\label{app:algorithm}

Algorithm~\ref{alg:tailor} states the procedure of Section~\ref{sec:method} in full, from feature selection through the out-of-range-only deployment.

\begin{algorithm}[!htbp]
\caption{TAILOR}
\label{alg:tailor}
\textbf{Input}: model-fitting data $\mathcal{D}$; number of routing features $k$; frozen LLM prior\\
\textbf{Output}: deployed predictor $\widehat{f}_{\mathrm{TAILOR}}$
\begin{algorithmic}[1]
\STATE Fit the base LightGBM $f_0$ and select influential continuous features $\mathcal{J}$
\FOR{each $j\in\mathcal{J}$}
\STATE Compute $\tau_j^{-}$ and $\tau_j^{+}$ from the marginal 10th and 90th percentiles
\STATE Construct $\mathcal{B}_j^{-}$ and $\mathcal{B}_j^{+}$ by \eqref{eq:border_sets}
\ENDFOR
\STATE Construct the support transformation $g$ from the elicited target support
\STATE Initialize $\widetilde{\mathcal{D}}\leftarrow\varnothing$
\FOR{each $j\in\mathcal{J}$ and $s\in\{-1,+1\}$}
\STATE Read the frozen prior $\mathcal{P}_{j,s}=(a_{j,s},r_{j,s},c_{j,s})$
\IF{$a_{j,s}=0$}
\STATE \textbf{continue}
\ENDIF
\STATE Estimate global and marginal-border derivatives
\STATE Apply the consensus gate and calibrate $\phi_{j,s}$
\IF{$\phi_{j,s}$ abstains}
\STATE \textbf{continue}
\ENDIF
\STATE Estimate the conditional transport path $\boldsymbol{\Gamma}_{j,s}$
\FOR{each seed $i\in\mathcal{B}_j^s$ and multiplier $\lambda\in\Lambda$}
\STATE Set $d = \lambda h_{ij,s}$ and construct $\mathbf{x}_{i,j,s}^{\mathrm{syn}}(d)$ by transport along $\boldsymbol{\Gamma}_{j,s}$
\STATE Construct $y_{i,j,s}^{\mathrm{syn}}(d)$ using \eqref{eq:synthetic_label}
\STATE Add the weighted synthetic pair to $\widetilde{\mathcal{D}}$
\ENDFOR
\ENDFOR
\IF{$\widetilde{\mathcal{D}}=\varnothing$}
\STATE \textbf{return} $f_0$
\ENDIF
\STATE Fit $\widehat{f}_{\mathrm{aug}}$ using \eqref{eq:augmented_objective}
\STATE \textbf{return} $\widehat{f}_{\mathrm{TAILOR}}(\mathbf{x}) = \widehat{f}_{\mathrm{aug}}(\mathbf{x})$ if $\mathbf{x}_{\mathcal{J}}\notin\prod_{j\in\mathcal{J}}[b_j^{-},b_j^{+}]$ else $f_0(\mathbf{x})$
\end{algorithmic}
\end{algorithm}

\section{Elicitation Prompt and Worked Example}
\label{app:prompts}

Elicitation is a single offline call per dataset. The system prompt fixes the role and the blindness constraints, the user message carries the dataset card followed by a fixed instruction block, and the response is one JSON object containing the target support and, for every feature, one rule for each end of its range. Listings~\ref{lst:prompt-support} and~\ref{lst:prompt-shape} give the support and tail-prior parts of the prompt in condensed form. Listings~\ref{lst:card-example} and~\ref{lst:prior-example} give a worked input card and its frozen response. UCI cards carry provider variable descriptions, units, and the dataset abstract. Kaggle cards carry the dataset title, target, and column names.

\begin{lstlisting}[caption={Support part of the elicitation prompt, condensed; the released code contains the byte-exact template.},label={lst:prompt-support},frame=lines,captionpos=t,aboveskip=\smallskipamount,belowskip=\smallskipamount]
SYSTEM
You are a domain expert in tabular regression.
Judge the target's support from its DEFINITION.
You have NOT seen the raw rows or the target's
values. Respond with strict JSON only.

USER
Target: {name}; {description}; units={units}

Return exactly:
{"target":{"support":"real|lower|upper|interval",
   "lower":number|null,"upper":number|null,
   "rationale":"short"}}

SUPPORT: declare a bound only when it is fixed by
the target's definition AND is an operative limit
of the measured scale; never from typical ranges
or remote physical constants (temperature is
'real').
\end{lstlisting}

\begin{table*}[!t]
\centering
{\small
\begin{tabular}{lccccccc}
\toprule
Method & Core & Border & OOR & $95\%$ CI & $q_{50}$ & W/T/L & $p_{\mathrm{Holm}}$ \\
\midrule
\multicolumn{8}{l}{\emph{Group A. Standalone models, serving all strata}}\\
LightGBM (reference) & 1.000 & 1.000 & 1.000 & -- & 1.000 & -- & -- \\
Ridge & 1.491 & 1.601 & 1.272 & [1.03, 1.58] & 1.064 & 20/0/30 & 1.000 \\
Polynomial ridge & 1.424 & 1.734 & 24.7 & [4.03, 51.3] & 1.630 & 10/0/40 & $<$0.001 \\
Linear-leaf ensemble & 0.986 & 0.972 & 1.330 & [1.05, 1.69] & 1.020 & 21/0/29 & 1.000 \\
XGBoost & 0.998 & 1.040 & 1.028 & [1.01, 1.05] & 1.013 & 17/0/33 & 0.094 \\
CatBoost & 1.002 & 0.987 & 1.024 & [1.00, 1.06] & 1.004 & 22/0/28 & 1.000 \\
Gaussian process (RBF) & 1.223 & 1.275 & 1.191 & [1.06, 1.32] & 1.103 & 11/0/39 & 0.011 \\
MLP & 1.199 & 1.320 & 1.309 & [1.04, 1.67] & 1.019 & 22/0/28 & 1.000 \\
\midrule
\multicolumn{8}{l}{\emph{Group B. Routed replacement on OOR points}}\\
\multicolumn{8}{l}{\emph{\quad border-only fit}}\\
Ridge & $\equiv 1$ & $\equiv 1$ & 1.272 & [1.02, 1.61] & 1.036 & 21/0/29 & 1.000 \\
Linear leaf & $\equiv 1$ & $\equiv 1$ & 1.347 & [1.11, 1.62] & 1.037 & 19/0/31 & 0.599 \\
Polynomial & $\equiv 1$ & $\equiv 1$ & 18.8 & [4.19, 41.1] & 1.500 & 7/0/43 & $<$0.001 \\
MLP & $\equiv 1$ & $\equiv 1$ & 1.425 & [1.11, 1.83] & 1.036 & 22/0/28 & 1.000 \\
\multicolumn{8}{l}{\emph{\quad residual, global fit}}\\
Ridge & $\equiv 1$ & $\equiv 1$ & 1.013 & [0.99, 1.06] & 0.999 & 29/1/20 & 1.000 \\
Linear leaf & $\equiv 1$ & $\equiv 1$ & 1.410 & [1.13, 1.85] & 1.064 & 10/0/40 & 0.001 \\
Polynomial & $\equiv 1$ & $\equiv 1$ & 6.904 & [2.22, 14.4] & 1.091 & 9/0/41 & $<$0.001 \\
MLP & $\equiv 1$ & $\equiv 1$ & 1.037 & [1.00, 1.08] & 1.005 & 22/0/28 & 1.000 \\
\multicolumn{8}{l}{\emph{\quad residual, border-only fit}}\\
Ridge & $\equiv 1$ & $\equiv 1$ & 1.011 & [0.98, 1.06] & 0.999 & 27/0/23 & 1.000 \\
Linear leaf & $\equiv 1$ & $\equiv 1$ & 1.522 & [1.15, 2.06] & 1.079 & 14/0/36 & $<$0.001 \\
Polynomial & $\equiv 1$ & $\equiv 1$ & 7.132 & [2.42, 13.2] & 1.162 & 8/0/42 & $<$0.001 \\
MLP & $\equiv 1$ & $\equiv 1$ & 1.052 & [1.00, 1.11] & 1.004 & 23/0/27 & 1.000 \\
\midrule
\multicolumn{8}{l}{\emph{Group C. Models designed for extrapolation}}\\
Engression & 1.298 & 101.7 & 1877.9 & [1.03, 5596.4] & 1.009 & 23/0/27 & 1.000 \\
RERF & 1.067 & 1.094 & 1.092 & [0.92, 1.32] & 0.991 & 27/0/23 & 1.000 \\
Xtrapolation & $\equiv 1$ & $\equiv 1$ & 3.740 & [1.63, 6.71] & 1.443 & 8/0/42 & $<$0.001 \\
\midrule
TAILOR (ours) & $\equiv 1$ & $\equiv 1$ & \textbf{0.946} & \textbf{[0.91, 0.98]} & \textbf{0.985} & \textbf{37/6/7} & \textbf{$<$0.001} \\
\bottomrule
\end{tabular}}
\caption{Full benchmark at $k=3$ over the 50 datasets. Columns and conventions match Table~\ref{tab:main}. Engression's OOR mean is set by \texttt{toyota\_corolla} and \texttt{energy\_efficiency}, whose retained training folds shrink to 394 and 128 rows at $k=3$, too few for its neural fit to converge, so its median is the robust metric here.}
\label{tab:main-k3}
\end{table*}

\begin{table*}[!t]
\centering
{\small
\begin{tabular}{lccccccc}
\toprule
Method & Core & Border & OOR & $95\%$ CI & $q_{50}$ & W/T/L & $p_{\mathrm{Holm}}$ \\
\midrule
\multicolumn{8}{l}{\emph{Group A. Standalone models, serving all strata}}\\
LightGBM (reference) & 1.000 & 1.000 & 1.000 & -- & 1.000 & -- & -- \\
Ridge & 1.437 & 1.427 & 1.267 & [1.03, 1.57] & 1.064 & 20/0/30 & 1.000 \\
Polynomial ridge & 1.332 & 1.853 & 25.8 & [5.44, 52.4] & 1.794 & 9/0/41 & $<$0.001 \\
Linear-leaf ensemble & 0.988 & 1.000 & 1.296 & [1.03, 1.64] & 1.032 & 20/0/30 & 1.000 \\
XGBoost & 1.002 & 1.031 & 1.070 & [1.02, 1.16] & 1.018 & 16/0/34 & 0.045 \\
CatBoost & 0.992 & 0.966 & 1.033 & [1.00, 1.07] & 1.001 & 24/0/26 & 1.000 \\
Gaussian process (RBF) & 1.170 & 1.229 & 1.145 & [1.03, 1.26] & 1.096 & 12/0/38 & 0.031 \\
MLP & 1.198 & 1.177 & 1.288 & [1.10, 1.50] & 1.080 & 20/0/30 & 1.000 \\
\midrule
\multicolumn{8}{l}{\emph{Group B. Routed replacement on OOR points}}\\
\multicolumn{8}{l}{\emph{\quad border-only fit}}\\
Ridge & $\equiv 1$ & $\equiv 1$ & 1.281 & [1.02, 1.62] & 1.036 & 20/0/30 & 1.000 \\
Linear leaf & $\equiv 1$ & $\equiv 1$ & 1.310 & [1.10, 1.57] & 1.048 & 18/1/31 & 0.404 \\
Polynomial & $\equiv 1$ & $\equiv 1$ & 18.1 & [5.36, 39.3] & 1.577 & 8/0/42 & $<$0.001 \\
MLP & $\equiv 1$ & $\equiv 1$ & 1.366 & [1.15, 1.63] & 1.097 & 18/0/32 & 0.396 \\
\multicolumn{8}{l}{\emph{\quad residual, global fit}}\\
Ridge & $\equiv 1$ & $\equiv 1$ & 1.020 & [0.99, 1.05] & 0.999 & 26/1/23 & 1.000 \\
Linear leaf & $\equiv 1$ & $\equiv 1$ & 1.410 & [1.13, 1.85] & 1.085 & 10/0/40 & 0.001 \\
Polynomial & $\equiv 1$ & $\equiv 1$ & 7.089 & [2.59, 14.4] & 1.166 & 8/0/42 & $<$0.001 \\
MLP & $\equiv 1$ & $\equiv 1$ & 1.061 & [1.01, 1.14] & 1.003 & 23/0/27 & 1.000 \\
\multicolumn{8}{l}{\emph{\quad residual, border-only fit}}\\
Ridge & $\equiv 1$ & $\equiv 1$ & 1.015 & [0.99, 1.05] & 1.001 & 24/0/26 & 1.000 \\
Linear leaf & $\equiv 1$ & $\equiv 1$ & 1.524 & [1.16, 2.06] & 1.105 & 9/0/41 & $<$0.001 \\
Polynomial & $\equiv 1$ & $\equiv 1$ & 7.626 & [3.27, 13.4] & 1.206 & 7/0/43 & $<$0.001 \\
MLP & $\equiv 1$ & $\equiv 1$ & 1.069 & [1.01, 1.15] & 1.003 & 20/0/30 & 1.000 \\
\midrule
\multicolumn{8}{l}{\emph{Group C. Models designed for extrapolation}}\\
Engression & 1.256 & 1.214 & 4730.4 & [1.05, 12883.6] & 1.031 & 22/0/28 & 1.000 \\
RERF & 1.047 & 1.066 & 1.093 & [0.92, 1.32] & 0.990 & 28/0/22 & 1.000 \\
Xtrapolation & $\equiv 1$ & $\equiv 1$ & 3.583 & [1.81, 6.17] & 1.642 & 7/0/43 & $<$0.001 \\
\midrule
TAILOR (ours) & $\equiv 1$ & $\equiv 1$ & \textbf{0.961} & \textbf{[0.93, 0.99]} & \textbf{0.990} & \textbf{32/7/11} & \textbf{0.020} \\
\bottomrule
\end{tabular}}
\caption{Full benchmark at $k=5$ over the 50 datasets, in the layout of Table~\ref{tab:main}. Engression again diverges on \texttt{toyota\_corolla} and \texttt{energy\_efficiency}, whose retained training folds shrink further to 65 and 48 rows, so the median remains the robust metric of its behavior.}
\label{tab:main-k5}
\end{table*}

\begin{lstlisting}[caption={Tail-prior part of the elicitation prompt, condensed; the released code contains the byte-exact template.},label={lst:prompt-shape},frame=lines,captionpos=t,aboveskip=\smallskipamount,belowskip=\smallskipamount]
SYSTEM
You are a domain expert in tabular regression.
For EACH feature, and separately for EACH of the
two ends of that feature's range, judge how the
target is expected to move as the feature travels
BEYOND that end. You have seen NO data: no rows,
no summary statistics, no target values, no
train/test split, no feature importances. Reason
from what the quantities mean. Respond with strict
JSON only.
USER
Dataset: {title}
Abstract: {description}
Features:
  - {name} [{description}] (units: {units})
Return exactly:
{"feature_rules":{
  "<exact feature name>":{
   "lower":{"direction":-1|0|1,
    "regime":"steady|decelerating|accelerating|turning",
    "confidence":0..1,"rationale":"short"},
   "upper":{"direction":-1|0|1,
    "regime":"steady|decelerating|accelerating|turning",
    "confidence":0..1,"rationale":"short"}}}}
RULES: both directions are OUTWARD. direction=+1
means the target rises as the feature increases
past the high end (upper), and also means it rises
as the feature decreases past the low end (lower).
direction=-1 means it falls in the same outward
sense; direction=0 is an explicit abstention for
that one side. For a turning tail, direction is
the pre-turn movement. steady keeps a similar
rate; decelerating levels off while keeping
direction; accelerating changes ever faster;
turning reverses beyond the range. Never state a
magnitude. Give BOTH sides for every exact feature
key; prefer abstention over guessing.
\end{lstlisting}

\begin{lstlisting}[caption={Worked example, input. The card built for Real Estate Valuation (UCI), condensed. The card is metadata only.},label={lst:card-example},frame=lines,captionpos=t,aboveskip=\smallskipamount,belowskip=\smallskipamount]
Dataset: Real Estate Valuation
Abstract: The market historical data set of real
  estate valuation are collected from Sindian
  Dist., New Taipei City, Taiwan. [...]
Target: Y house price of unit area; units=10000
  New Taiwan Dollar/Ping (1 Ping = 3.3 m^2)
Features:
  - transaction_date
  - house_age
  - distance_to_mrt
  - latitude
  - longitude
\end{lstlisting}

\begin{lstlisting}[caption={Worked example, output. The frozen prior stored for the card in Listing~\ref{lst:card-example}, verbatim and abridged to two of five features, each carrying one signed direction rule per side.},label={lst:prior-example},frame=lines,captionpos=t,aboveskip=\smallskipamount,belowskip=\smallskipamount]
{"target":{"support":"lower","lower":0.0,
   "upper":null,
   "rationale":"House price per unit area is a
     monetary amount that cannot be negative by
     definition, but has no fixed upper bound."},
 "feature_rules":{
  "distance_to_mrt":{
   "upper":{"direction":-1,
     "regime":"decelerating","confidence":0.8,
     "rationale":"Proximity to MRT strongly drives
       prices; as distance increases beyond the
       observed maximum, the marginal negative
       effect diminishes [...]"},
   "lower":{"direction":1,
     "regime":"decelerating","confidence":0.8,
     "rationale":"As distance_to_mrt decreases
       below its lowest observed value, Y house
       price of unit area rises [...]"}},
  "latitude":{
   "upper":{"direction":0,"regime":"steady",
     "confidence":0.2,
     "rationale":"[...] Extrapolating beyond the
       observed range leaves the study area
       entirely, making any directional claim
       unreliable."},
   "lower":{"direction":0,"regime":"steady",
     "confidence":0.3,
     "rationale":"[...] non-monotone; moving
       further south could enter less desirable
       or more desirable sub-areas [...]"}},
  ... (3 more features)}}
\end{lstlisting}

\section{Full Model Tables at $k=3$ and $k=5$}
\label{app:ksweep}

The routing block of Table~\ref{tab:ablation} reports only the TAILOR row at $k=3$ and $k=5$, because the routing dimension is the one ablation that also moves the baselines and the strata. This section gives the complete model comparison at each setting, in Table~\ref{tab:main-k3} and Table~\ref{tab:main-k5}. Raising $k$ enlarges the OOR region, from a held-out share of $20\%$ at $k=1$ to $44\%$ at $k=3$ and $56\%$ at $k=5$, so the tables describe a progressively larger and harder extrapolation region.

As $k$ grows, the overall pattern is unchanged. TAILOR is again the only method whose mean OOR ratio is below one and stays significant. It reaches a mean of 0.946 with a median of 0.985 at $k=3$, and a mean of 0.961 with a median of 0.990 at $k=5$. The OOR region at higher $k$ is both wider and harder, and TAILOR keeps the best mean and the best median at every setting, which indicates that its advantage does not depend on the specific choice $k=1$.

\begin{table}[!htbp]
\centering
\setlength{\tabcolsep}{3pt}
{\small
\begin{tabular}{@{}>{\raggedright\arraybackslash}p{0.42\columnwidth}>{\raggedright\arraybackslash}p{0.55\columnwidth}@{}}
\toprule
Constant & Value \\
\midrule
\multicolumn{2}{l}{\emph{Protocol}}\\
Cross-validation folds & 5, random, seed 42 \\
Routing features $k$ & 1 (canonical), both ends held out \\
OOR quantile (lower / upper) & 0.10 / 0.90, full training fold \\
Border quantile (lower / upper) & 0.10 / 0.90, retained rows \\
Minimum dataset size & 30 rows \\
Inner OOF folds (residual targets) & 3 \\
\midrule
\multicolumn{2}{l}{\emph{LightGBM}}\\
Trees / learning rate & 600 / 0.03 \\
Leaves / min child samples & 31 / 15 \\
Subsample / feature fraction & 0.90 / 0.90 \\
$L_1$ / $L_2$ regularization & 0.0 / 1.0 \\
\midrule
\multicolumn{2}{l}{\emph{Specialists}}\\
Ridge $\alpha$ & 10.0 \\
Linear-leaf ensemble & LGBM params, 15 leaves, \\
& min child 30, linear $\lambda = 1.0$ \\
XGBoost / CatBoost & matched to the LightGBM budget \\
Other baselines & fixed defaults; the RBF GP is fit \\
& on a seeded 1{,}000-row subsample \\
\midrule
\multicolumn{2}{l}{\emph{Extrapolation baselines}}\\
Engression & 2 layers, width 100, noise dim 100, \\
& learning rate $10^{-3}$, 500 epochs, full batch \\
RERF & Lasso $\alpha = 0.05$ on standardized $y$, \\
& 500 trees, min leaf 5, mtry $=\lfloor p/3\rfloor$ \\
Xtrapolation & order 1, min leaf 120, 50 trees, \\
& 200 neighbors, $\alpha = \beta = 0$, 5{,}000-row cap \\
\midrule
\multicolumn{2}{l}{\emph{TAILOR}}\\
Depth multipliers $\Lambda$ & $\{0.5, 1, 2, 3\}$ \\
Synthetic base weight $\gamma$ & 0.3 \\
Support margin $\varepsilon$ & $10^{-3}$ of retained range \\
Synthetic labels & unclipped; $g^{-1}$ keeps them in support \\
Synthetic row cap & 30{,}000 \\
Minimum rows per local fit & 10 \\
\midrule
\multicolumn{2}{l}{\emph{Elicitation}}\\
LLM & \texttt{claude-sonnet-4-6 (Bedrock)} \\
Decoding & temperature 0, max 32{,}768 tokens \\
\bottomrule
\end{tabular}}
\caption{All constants of the protocol, the models, and TAILOR. The elicited JSON files are frozen and released, so every result is reproducible without further LLM access.}
\label{tab:hparams}
\end{table}

\section{Dataset Details}
\label{app:datasets}

Table~\ref{tab:datasets} summarizes both suites before the per-dataset listing.

\begin{table}[H]
\centering
\setlength{\tabcolsep}{3pt}
{\small
\begin{tabular}{lcccc}
\toprule
Suite & \#Data & $n$ & $p$ & $p_{\mathrm{aux}}$ \\
\midrule
UCI    & 18 & 5026 [201, 36733] & 6.5 [3, 109] & 2 [0, 9] \\
Kaggle & 32 & 8257 [1337, 41544] & 4 [1, 115] & 4 [0, 59] \\
\midrule
All    & 50 & 7537 [201, 41544] & 5 [1, 115] & 4 [0, 59] \\
\bottomrule
\end{tabular}}
\caption{\textbf{Dataset statistics.} $n$ is the row count and $p$ is the number of continuous features. $p_{\mathrm{aux}}$ counts the non-continuous columns that reach every model through the auxiliary lane, before one-hot encoding. Each entry is the median over the suite with the range in brackets.}
\label{tab:datasets}
\end{table}

\begin{table*}[!tp]
\centering
\setlength{\tabcolsep}{2.5pt}
{\small
\begin{tabular}{llrrrllllrr}
\toprule
Dataset & Suite & $n$ & $p$ & $p_{\mathrm{aux}}$ & Target & Support & Routing feature & OOR share & LGBM OOR/core & TAILOR \\
\midrule
air\_quality\_it & Kaggle & 7674 & 12 & 0 & CO(GT) & lower & C6H6(GT) & 20\% & 2.68 & 0.600 \\
ames\_house & Kaggle & 1460 & 19 & 59 & SalePrice & lower & GrLivArea & 20\% & 3.12 & 1.001 \\
bd\_house & Kaggle & 3865 & 1 & 4 & Price\_in\_taka & lower & Floor\_area & 20\% & 3.07 & 0.984 \\
bengaluru\_house & Kaggle & 13320 & 1 & 4 & price & lower & total\_sqft & 21\% & 7.09 & 0.939 \\
big\_mart & Kaggle & 8523 & 3 & 7 & Item\_Outlet.. & lower & Item\_MRP & 20\% & 1.29 & 1.003 \\
ca\_housing & Kaggle & 20640 & 4 & 5 & median\_hous.. & lower & median\_income & 20\% & 1.57 & 0.858 \\
cars\_msrp & Kaggle & 28126 & 1 & 4 & msrp & lower & miles\_per\_g.. & 22\% & 3.36 & 1.000 \\
cars\_rohith & Kaggle & 10000 & 3 & 8 & price\_usd & lower & engine\_cc & 35\% & 1.78 & 1.000 \\
cars\_scraped & Kaggle & 2840 & 1 & 1 & price & lower & miles & 20\% & 1.51 & 0.997 \\
cars\_vrajesh & Kaggle & 7400 & 2 & 15 & sale\_price & lower & kms\_run & 20\% & 1.45 & 0.990 \\
crop\_farm & Kaggle & 3000 & 5 & 0 & crop\_yield & lower & farm\_size\_h.. & 20\% & 8.63 & 0.766 \\
crop\_yield\_india & Kaggle & 19689 & 3 & 2 & Yield & lower & Annual\_Rain.. & 20\% & 0.66 & 0.951 \\
family\_income & Kaggle & 41544 & 22 & 35 & Total House.. & lower & Miscellaneo.. & 20\% & 4.82 & 0.864 \\
greenhouse\_yield & Kaggle & 10400 & 13 & 3 & yield\_kg\_pe.. & lower & fertilizer\_.. & 18\% & 1.04 & 1.000 \\
india\_house & Kaggle & 29451 & 3 & 7 & TARGET(PRIC.. & lower & SQUARE\_FT & 20\% & 3.71 & 0.989 \\
insurance\_usa & Kaggle & 1337 & 3 & 16 & charges & lower & risk\_score & 20\% & 1.14 & 0.913 \\
kc\_house & Kaggle & 21613 & 10 & 8 & price & lower & sqft\_living & 20\% & 4.24 & 0.896 \\
life\_exp & Kaggle & 2848 & 10 & 6 & Life expect.. & interval & HIV/AIDS & 71\% & 2.82 & 1.000 \\
life\_exp\_wb & Kaggle & 3118 & 10 & 3 & Life Expect.. & interval & Communicable & 20\% & 5.20 & 0.952 \\
life\_exp\_who & Kaggle & 2864 & 15 & 4 & Life\_expect.. & interval & Under\_five\_.. & 20\% & 6.00 & 0.786 \\
mumbai\_rent & Kaggle & 5000 & 2 & 5 & price & lower & longitude & 20\% & 1.59 & 1.038 \\
paris\_house & Kaggle & 10000 & 4 & 12 & price & lower & squareMeters & 20\% & 19.74 & 0.296 \\
pm25\_beijing & Kaggle & 34368 & 10 & 5 & PM2.5 & lower & PM10 & 20\% & 4.28 & 0.818 \\
power\_gen & Kaggle & 17280 & 115 & 0 & GENERATOR MW & lower & TOTAL AIR F.. & 20\% & 15.31 & 0.998 \\
retail\_sim & Kaggle & 15000 & 8 & 1 & return\_rate & interval & customer\_se.. & 20\% & 1.60 & 0.853 \\
\bottomrule
\end{tabular}}
\caption{\textbf{Dataset catalog and per-dataset results}, part 1 of 2. $n$ counts rows after target-missing rows are dropped; $p$ counts the continuous features that form the extrapolation lane and $p_{\mathrm{aux}}$ the non-continuous columns in the auxiliary lane; Support is the elicited target support class; the routing feature is the modal top-importance feature across folds; OOR share is the fraction of held-out points routed beyond range at $k=1$; TAILOR is the per-dataset OOR RMSE ratio to LightGBM.}
\label{tab:datasets-full}
\end{table*}

\begin{table*}[!tp]
\centering
\setlength{\tabcolsep}{2.5pt}
{\small
\begin{tabular}{llrrrllllrr}
\toprule
Dataset & Suite & $n$ & $p$ & $p_{\mathrm{aux}}$ & Target & Support & Routing feature & OOR share & LGBM OOR/core & TAILOR \\
\midrule
rice\_yield & Kaggle & 16124 & 72 & 2 & RICE YIELD .. & lower & WHEAT PRODU.. & 24\% & 2.26 & 0.988 \\
tehran\_house & Kaggle & 3479 & 1 & 4 & Price & lower & Area & 21\% & 6.44 & 0.906 \\
toyota\_corolla & Kaggle & 1436 & 5 & 31 & Price & lower & KM & 20\% & 2.03 & 0.909 \\
uae\_cars & Kaggle & 10000 & 1 & 7 & Price & lower & Mileage & 20\% & 1.10 & 0.998 \\
us\_sales & Kaggle & 7991 & 2 & 4 & Unit Price & lower & Unit Cost & 20\% & 1.73 & 0.712 \\
used\_cars & Kaggle & 4009 & 1 & 4 & price & lower & milage & 20\% & 1.79 & 0.988 \\
walmart & Kaggle & 6435 & 4 & 2 & Weekly\_Sales & lower & Unemployment & 20\% & 3.30 & 1.006 \\
abalone & UCI & 4177 & 7 & 1 & Rings & lower & Shell\_weight & 20\% & 1.34 & 0.898 \\
airfoil & UCI & 1503 & 3 & 2 & scaled-soun.. & real & suction-sid.. & 21\% & 4.37 & 1.000 \\
appliances\_energy & UCI & 19735 & 24 & 1 & Appliances & lower & RH\_1 & 20\% & 1.55 & 1.000 \\
auto\_mpg & UCI & 398 & 4 & 3 & mpg & lower & displacement & 22\% & 1.49 & 0.973 \\
automobile\_price & UCI & 201 & 14 & 9 & price & lower & engine-size & 24\% & 3.84 & 0.975 \\
bike\_sharing & UCI & 17379 & 4 & 8 & cnt & lower & atemp & 21\% & 1.30 & 1.022 \\
ccpp & UCI & 9568 & 4 & 0 & PE & lower & AT & 20\% & 2.12 & 0.772 \\
communities\_crime & UCI & 1994 & 109 & 9 & ViolentCrim.. & interval & PctIlleg & 23\% & 1.36 & 0.981 \\
concrete & UCI & 1030 & 6 & 2 & Concrete co.. & lower & Cement & 22\% & 1.88 & 1.036 \\
electrical\_grid\_.. & UCI & 10000 & 12 & 0 & stab & real & tau3 & 20\% & 1.46 & 0.990 \\
energy\_efficiency & UCI & 768 & 6 & 2 & Y1 & lower & X1\_relative.. & 33\% & 5.56 & 1.000 \\
forest\_fires & UCI & 517 & 5 & 7 & area & lower & temp & 21\% & 3.00 & 1.167 \\
gas\_turbine\_emis.. & UCI & 36733 & 10 & 1 & CO & lower & TIT & 24\% & 2.01 & 1.052 \\
parkinsons\_telem.. & UCI & 5875 & 17 & 2 & total\_UPDRS & lower & DFA & 20\% & 1.80 & 1.000 \\
real\_estate & UCI & 414 & 5 & 1 & Y house pri.. & lower & distance\_to.. & 20\% & 1.23 & 0.951 \\
seoul\_bike\_sharing & UCI & 8760 & 4 & 7 & Rented Bike.. & lower & Temperature & 20\% & 0.98 & 0.982 \\
superconductivity & UCI & 21263 & 78 & 3 & critical\_temp & lower & range\_Therm.. & 60\% & 9.26 & 1.000 \\
wine\_quality & UCI & 6497 & 11 & 0 & quality & interval & alcohol & 21\% & 1.26 & 0.988 \\
\bottomrule
\end{tabular}}
\caption{\textbf{Dataset catalog and per-dataset results}, part 2 of 2. Columns as in Table~\ref{tab:datasets-full}.}
\label{tab:datasets-full-2}
\end{table*}

Table~\ref{tab:datasets-full} and Table~\ref{tab:datasets-full-2} list all 50 datasets with their size, target, elicited support, routing feature, held-out OOR share, the LightGBM OOR-to-core degradation, and the TAILOR ratio. The suites span engineering, energy, housing, environmental, and socioeconomic targets, and all model inputs are numeric once the auxiliary lane is encoded. Table~\ref{tab:prior-stats} then summarizes the elicited tail priors across all feature rules.

\begin{table}[H]
\centering
{\small
\begin{tabular}{lcccc}
\toprule
Direction & Steady & Decel. & Accel. & Turning \\
\midrule
$+1$ & 66 & 291 & 45 & 16 \\
$-1$ & 27 & 426 & 35 & 3 \\
$0$ (abstain) & 465 & 1 & 0 & 3 \\
\bottomrule
\end{tabular}}
\caption{Distribution of the 1{,}378 elicited tail priors over all feature rules across the 50 datasets, one rule per feature and side. The elicited supports are 42 lower-bounded, 6 interval, and 2 unbounded targets, and the LLM abstains on 34.0\% of feature rules.}
\label{tab:prior-stats}
\end{table}

\section{Hyperparameters and Constants}
\label{app:hparams}

No hyperparameter is tuned per dataset. All values were fixed before the method comparison and are shared across all 50 datasets. Table~\ref{tab:hparams} lists them.

\section{Reproducibility Details}
\label{app:compute}

All experiments run on a single CPU workstation (Apple M3, 16\,GB RAM, macOS 14.6; Python 3.13, LightGBM 4.6, scikit-learn 1.8). One full pass of the core pipeline over the 50 datasets takes about 2 hours. Elicitation uses Claude Sonnet 4.6 through Amazon Bedrock at temperature zero, with a single call per dataset, 50 calls in total, each capped at 32{,}768 output tokens. The frozen JSON files are provided along with the code. Random seeds are fixed throughout. The folds, the subsampling, and the row selection under the synthetic-row cap all derive from seed 42, and the bootstrap resampling uses its own fixed seed. Every reported error statistic pools the five cross-validation folds of the evaluation protocol, and each bootstrap confidence interval uses 10{,}000 resamples over datasets. Appendix~\ref{app:datasets} reports the per-dataset TAILOR ratios, and per-dataset ratios for every compared model are in the released result files. Code, prompts, elicited JSON files, and result CSVs are released.

\end{document}